\documentclass[11pt,reqno]{amsart}
\usepackage[T1]{fontenc}
\usepackage{lmodern}
\usepackage[letterpaper,textwidth=5.95in,textheight=8.45in,centering]{geometry}
\usepackage{amsmath,amssymb}
\usepackage{booktabs}
\usepackage[hidelinks,pdfusetitle]{hyperref}
\newtheorem{theorem}{Theorem}[section]
\newtheorem{lemma}[theorem]{Lemma}

\newtheorem{proposition}[theorem]{Proposition}
\theoremstyle{definition}

\theoremstyle{remark}
\newtheorem{remark}[theorem]{Remark}
\numberwithin{equation}{section}
\newcommand{\R}{\mathbb R}

\newcommand{\E}{\mathbb E}
\newcommand{\PP}{\mathbb P}

\newcommand{\one}{\mathbf{1}}
\newcommand{\norm}[1]{\lVert#1\rVert}

\newcommand{\doi}[1]{\href{https://doi.org/#1}{\nolinkurl{doi:#1}}}
\newcommand{\eprint}[1]{\href{https://arxiv.org/abs/#1}{\nolinkurl{arXiv:#1}}}
\allowdisplaybreaks[1]

\newcommand{\dd}{\,\mathrm d}
\newcommand{\KL}{\operatorname{KL}}

\newcommand{\loss}{\mathcal F}
\newcommand{\Hent}{\mathcal H}
\newcommand{\WW}{\mathcal W}

\title[Convex bandits on an interval]{The minimax regret of convex bandits on an interval}
\author{Andrew Gao}
\author{William Gao}
\thanks{Both authors are at Stanford University.}
\date{}
\hypersetup{pdftitle={The minimax regret of convex bandits on an interval},pdfauthor={Andrew Gao and William Gao}}
\subjclass[2020]{Primary 68Q32, 62L05; Secondary 90C25, 68W27}
\keywords{Bandit convex optimization, minimax regret, adaptive adversaries, derivative-free optimization}

\begin{document}

\begin{abstract}
We determine the cost of allowing a convex loss to change between
rounds of a one-dimensional bandit problem. With $T$ rounds and
convex losses from $[0,1]$ to $[0,1]$, the minimax expected regret
against the best fixed point in hindsight is of order $\sqrt{T\log(2T)}$.
Even a deterministic sequence of quadratics fixed before play forces
this rate with exact feedback. The upper bound allows losses chosen
as functions of past actions and observations, with conditionally
centered noise of bounded variance. For a fixed unknown loss with
such noise the order is $\sqrt T$. In the lower bound the successive
minimizers lie in nested intervals. For the upper bound we track
the conditional probabilities that the best point in hindsight
lies in each of a family of dyadic intervals.
\end{abstract}
\maketitle

\section{Introduction}

Does a changing convex objective cost more to learn than a fixed one
in dimension one? Lattimore asks this in the author-hosted version
of \cite[Note~14.xii, p.~239]{book}. The same note in the revised
text \cite[p.~241]{bookv} asks whether a logarithmic factor is
necessary. See also~\cite{Question}. For bounded convex losses on an
interval, Bubeck, Dekel, Koren and Peres~\cite{BDKP} proved an
$O(\sqrt T\log T)$ upper bound for the adversarial problem.
The classical two-point lower bound of order $\sqrt T$ already
holds for two fixed affine functions with noisy observations
(see \cite[\S2.3]{book} for background and Section~\ref{sec:stochastic}
for the two-point argument). We show that the adversarial
rate lies strictly between these bounds, and that the stationary
problem attains the smaller rate.

Let $\loss$ be the convex functions from $[0,1]$ to $[0,1]$. At time
$t$ the learner plays $X_t\in[0,1]$ and observes
\[
                       Y_t=f_t(X_t)+\xi_t .
\]
The learner may use the previous actions and observations and its
own randomness. The loss $f_t\in\loss$ is chosen before the fresh
action randomization. We measure regret by
\begin{equation}\label{eq:reg}
 R_T=\sum_{t=1}^T f_t(X_t)-\inf_{x\in[0,1]}\sum_{t=1}^T f_t(x).
\end{equation}
For random losses this is the infimum on the realized sequence,
taken \emph{inside} the expectation. We do not assume a common
Lipschitz constant or attainment of the infimum. The infimum is
measurable since it is unchanged on restricting to the rationals in
$[0,1]$, by continuity in the interior.

Write $\Hent_{t-1}=\sigma(X_s,Y_s:s<t)$ for the public past.
For a fixed loss list, or for $f_t$ determined by the public past,
our noise assumption is
\begin{equation}\label{eq:noise}
 \E[\xi_t\mid\Hent_{t-1},X_t]=0,\qquad
 \E[\xi_t^2\mid\Hent_{t-1},X_t]\le 1 .
\end{equation}
This follows from the conditional subgaussian assumption
in~\cite[Assumption 1.4]{book}. The adversary can choose the
distribution of $\xi_t$ as a function of the current action.
We take all strategies and evaluations to be measurable. The horizon
is known to the learner.

\begin{theorem}\label{thm:main}
For each positive integer $T$ the infimum over randomized policies of
the supremum of $\E R_T$ over the specified environments has the
following orders.
\begin{enumerate}
\item If $f_t=f$ for a fixed unknown $f\in\loss$ and
\eqref{eq:noise} holds, the order is $\sqrt T$.
\item If the list $f_1,\ldots,f_T$ is arbitrary and fixed in
advance, the order is $\sqrt{T\log(2T)}$. The same order holds
for losses chosen as deterministic functions of the public past. In both
adversarial settings the order holds with exact observations and
also with noise satisfying \eqref{eq:noise}.
\end{enumerate}
All constants are absolute. The lower bound in part (2) holds even
with exact observations of quadratic polynomials of degree at most
two and slopes bounded in absolute value by $1/2$. The lower bound
in part (1) holds under the conditional subgaussian assumption.
\end{theorem}

The adaptive upper bound also holds for a randomized environment
with unobserved past losses if the two moment conditions in
\eqref{eq:noise} hold after conditioning additionally on the loss
history through the present round. The learner uses fresh randomness
independent of this history given the public past. We make precise
the conditioning needed for this assertion in Section~\ref{sec:extension}.
If the losses contain hidden randomness, the public-history condition
of \cite[Assumption 1.4]{book} alone can lead to linear regret even
for a random list drawn in advance. Remark~\ref{rem:noise} gives an example.

\subsection{Proof ideas}

For the lower bound we use a sequence of blocks. In each block the
learner faces a test between two possible minimizers. The loss
functions have random additive constants in the testing argument,
which we subsequently fix by averaging. Thus the learner sees the
exact loss, including its constant term. Assigning a cost to each
test is only part of the argument. Summing regret against the separate
block minimizers would give the learner a moving comparator. We
increase the curvature as the separation between the two alternatives
shrinks. The resulting tests have equal costs, and the \emph{last}
minimizer remains a good comparator in every preceding block.

For the upper bound we use the Bayesian reduction of~\cite{BDKP}.
On a grid, the relevant unknown is the single index $J$ that
minimizes the sum in \eqref{eq:reg}. The usual entropy of $J$ controls
the information obtained from a query. For our bound we need
additional control on rare events of the form $J\in A$, where $A$
is a dyadic interval near a region of high probability. Two
linear weights on $A$ allow us to extrapolate secants before taking
absolute values. We charge their changes to a sum of concave
functions, capped so that each scale contributes only a constant.

There is a further issue for an adaptive opponent. Changing the
distribution of the present action can change the law of $J$.
For instance, the opponent can use the first action as the minimizer
of every subsequent loss. We therefore track the conditional law
of $J$ both with and without knowledge of the opponent's tree.
A comparison of each mixed action with its midpoint with a pure
action accounts for both changes. This gives a backward induction
in which the comparison index may be assigned at the terminal
history in any manner.

\subsection{Related work}
The argument of~\cite[Theorem 7]{BDKP} uses convexity of conditional
mean losses, an information ratio and minimax duality. Information
ratios for posterior sampling were developed by Russo and Van Roy
\cite{RV}. Lattimore and Szepesv\'ari~\cite[Theorem~3]{LS}
give a martingale potential bound for Bayesian regret.
See also Lattimore and Gy\"orgy~\cite{LG} on the relation
with mirror descent. Our local inequality and the two conditional
laws used in the induction are given in Sections~\ref{sec:local}
and~\ref{sec:prior}.

Bakhtiari et al.~\cite{Bak}, He and Zhang~\cite{He}, and
\cite{mt} obtain guarantees for adversarial convex bandits in
general dimension. The bounds cited here retain powers of $\log T$
larger than $1/2$ in dimension one. Our concern is the dependence
on $T$, with no bound on computation. For exact, bounded quadratic losses alone, the upper order
$O(\sqrt{T\log(2T)})$ already follows from
\cite[Theorem~7.23]{book}.

Shamir~\cite[Theorem~6]{Sh} quantifies the cost of learning the
linear term of a noisy quadratic. For shifted quadratics at several
scales see \cite[Appendix C]{ZZM}. Li, Wang and Zhou
\cite[\S3.2]{LWZ} obtain a $\sqrt{T\log T}$ lower bound by nested
intervals in a contextual linear bandit problem. Their action sets
change and the comparison is to the best action at each round.
Here the action interval stays fixed. We charge the losses at
all scales to one point and choose the intercepts deterministically
to obtain the lower bound with exact observations.

For stationary losses, earlier cumulative regret bounds with logarithmic
factors include the one-dimensional Lipschitz result of Agarwal et al.
\cite[Theorem 1]{AFHKR} and the general-dimensional bounds of Lattimore
and Gy\"orgy~\cite[Theorem 1]{LGsto}. Our stationary upper bound follows the method of
Carpentier, Rouyer, Tsybakov and Akhavan~\cite{CRTA} for simple
regret. Their proof already contains the estimates needed for
a cumulative bound in their model. Indeed, (6) and (9) there
bound the number of queries per phase and the number of phases
at a given scale. At range $\Delta\asymp 2^j/\sqrt T$ the
charge for the ranges of the queried intervals is
$O(\sqrt T(1+j)^5 2^{-j})$. Their Appendix~A.2 controls the cost
after a first failure and the errors from earlier phases.
Section~\ref{sec:stochastic} gives a direct cumulative argument
for conditionally centered errors using only second moments.
The result of Cheshire, M\'enard and Carpentier~\cite{CMC} cited in
the author-hosted text~\cite[Note~14.xii]{book} concerns thresholding. Its loss is the
largest gap from the threshold among misclassified arms. That lower
bound does not apply to recommending a point of small loss. For the
latter objective the expected simple regret bound in
\cite[Corollary 4.2]{CRTA} is $O(T^{-1/2})$.
Throughout, $\log$ denotes the natural logarithm unless a base
is indicated.

\section{A lower bound with exact observations}\label{sec:lower}

We use losses of the form
\begin{equation}\label{eq:poly}
             f(x)=\frac12+\frac14\big(z+g(x-b)^2\big),
 \qquad |z|\le1,\qquad 0\le g,b\le1 .
\end{equation}
We first study a block of $n$ rounds with a common $g$ and a center
$b$ equal to either $c+s$ or $c-s$. Take $c\pm s\in[0,1]$.
Both losses give the same observation at $c$ for any given intercept.
Moving away from $c$ helps distinguish the centers but increases the
average squared distance from them.

\begin{lemma}\label{lem:block}
Suppose $s>0$ and $1024ng^2s^4\le1$. For any distribution of the
state of the learner at entry to the block there exist a center
$b\in\{c-s,c+s\}$ and a deterministic sequence of $n$ intercepts
in $[-1,1]$ such that, for every $w$ with $|w-b|\le s/7$,
\[
                  \E\sum_{t=1}^n(f_t(X_t)-f_t(w))\ge ngs^2/8 .
\]
The choices are independent of the realization of the learner's state.
\end{lemma}

\begin{proof}
Include all future randomization in the learner's state and, for
the moment, sample the intercepts independently with density
$K^2/Z$, where
\[
           K(z)=(1-|z|)_+,\qquad Z=\int_\R K(z)^2\,\dd z=2/3 .
\]
At a state $\omega$, write $X$ for the current action minus $c$.
Given the sign of the displacement, the rescaled observed loss
$y=4(f_t(X+c)-1/2)$ has one of the two densities
\[
      P(y)^2/Z,\quad Q(y)^2/Z,\qquad
      P(y)=K(y-u),\quad Q(y)=K(y-v),
\]
with $u=g(X-s)^2$ and $v=g(X+s)^2$. Both densities are supported
in $[-2,2]$.

Let $V_k^\pm(\omega)$ be the expected sum of squared distances from
$c\pm s$ in the next $k$ rounds, with the corresponding sign fixed.
States include the current date. For $a,b_0\in\R$ put
\[
                  C(a,b_0)=a^2+b_0^2-4(a-b_0)^2 .
\]
We claim that for $0\le k\le n$,
\begin{equation}\label{eq:bell}
         a^2V_k^+(\omega)+b_0^2V_k^-(\omega)
                      \ge k s^2 C(a,b_0)
\end{equation}
at every relevant state. The two arguments of $C$ will be multiplied
by the square roots of the likelihoods.

The immediate
cost satisfies
\[
 a^2(X-s)^2+b_0^2(X+s)^2
 \ge s^2 C(a,b_0)+\tfrac12(a^2+b_0^2)X^2 ,
\]
since the difference is
$\big(((a+b_0)X-4(a-b_0)s)^2+((a-b_0)X)^2\big)/4$.
Also, as $K$ is $1$-Lipschitz,
\[
 \frac1Z\int_{-2}^2 C(aP,b_0 Q)\,\dd y
   = C(a,b_0)-\frac{4ab_0}{Z}\int_{-2}^2(P-Q)^2\,\dd y
   \ge C(a,b_0)-32(a^2+b_0^2)(u-v)^2.
\]
At the same observed $y$ the new state is the same under both signs.
Apply \eqref{eq:bell} with $k$ remaining rounds at this new state,
using $aP,b_0Q$, and integrate with measure $\dd y/Z$.
The possible loss in the induction step is at most
\[
 32ks^2(a^2+b_0^2)(u-v)^2
 =512kg^2s^4(a^2+b_0^2)X^2
 \le\tfrac12(a^2+b_0^2)X^2.
\]
The last term is covered by the immediate cost, proving
\eqref{eq:bell} by induction from $k=0$.

Set both likelihood amplitudes equal to one and average over the
incoming state. Since $C(1,1)=2$, one of the signs gives expected
squared error at least $ns^2$. Fix it. By averaging we can choose
the intercept list so that the expected squared error over the
learner's randomness is at least $3ns^2/4$. All quantities being
integrated are bounded and measurable. A point $w$ in the stated
range costs at most $ns^2/49$ in squared distance. Subtracting and
multiplying by $g/4$ proves the assertion.
\end{proof}

\begin{proof}[Adversarial lower bound in Theorem~\ref{thm:main}]
Set
\[
  m=\lfloor\log_{8192}T\rfloor,\qquad
  J_0=m+1,\qquad n=\lfloor T/J_0\rfloor .
\]
Since $4096^m(m+1)\le8192^m\le T$, we have $4096^m\le n$.
Starting at $c_0=1/2$ use $J_0$ blocks of length $n$ with
\[
                 s_j=8^{-j},\qquad
                 g_j=64^{j-1}/\sqrt n,\qquad 1\le j\le J_0.
\]
We have $g_j\le1$, $1024ng_j^2s_j^4=1/4$, and the sum of all
displacements is at most $1/7$. Given the already fixed blocks,
apply Lemma~\ref{lem:block} to the induced distribution of the
learner's state to fix $c_j=c_{j-1}\pm s_j$ and the next intercepts.
This fixes the entire loss list before the learner draws its random
tape.

For every $j$, the final center satisfies
$|c_{J_0}-c_j|\le\sum_{i>j}s_i\le s_j/7$. Hence the same point
$c_{J_0}$ is an admissible comparator for every block. Pad the last
$T-nJ_0$ rounds with constant losses. Then
\[
 \E R_T\ge\sum_{j=1}^{J_0}ng_js_j^2/8
       =\frac{J_0\sqrt n}{512}
       \ge\frac{\sqrt{T\log(2T)}}{3072},
\]
where we used $T\le2nJ_0$ and $\log(2T)\le14J_0$. The functions
in \eqref{eq:poly} take values in $[0,1]$ and have absolute slope
at most $1/2$ on the interval.
\end{proof}

\section{A one-step inequality for convex losses}\label{sec:local}

Let $N=2^L$ with $L\ge1$, and identify the grid with
$I_N=\{0,\ldots,N-1\}$. Convexity on $I_N$ means that the successive
differences are nondecreasing. Consider a random convex loss
$f:I_N\to[0,1]$ and a random label $J\in I_N$ with any joint law.
Put
\[
 p_i=\PP(J=i),\quad f_i(x)=\E[f(x)\mid J=i],\quad
 F(x)=\E f(x),\quad g=\E f(J).
\]
Set $f_i=0$ at null labels. For $0\le w\le1$ on $I_N$ define
\[
 a_w=\E w(J),\qquad e_w(x)=\E[w(J)(f(x)-F(x))],\qquad
 b(x)=\sum_i p_i|f_i(x)-F(x)|.
\]
The label need not minimize $f$.

For each $h=1,2,4,\ldots,N/2$ partition $I_N$ into consecutive
intervals $A$ of $h$ indices starting at multiples of $h$.
Let $A^+$ contain $A$ and its extension by $400h$ positions in
each direction, intersected with $I_N$. Use the three weights
$\WW_A$ given on $A$ by
\[
          1,\qquad (i-\min A)/h,\qquad(\max A-i)/h ,
\]
and zero elsewhere. The two linear weights correspond to the two
orientations of the interval. Write $p(A)=\sum_{i\in A}p_i$ and put
\begin{equation}\label{eq:D}
 D(x)=b(x)^2+
      \max_{\substack{A:\ p(A^+)\ge1/2\\w\in\WW_A,\ a_w>0}}
                     \frac{e_w(x)^2}{a_w^{5/4}},
\end{equation}
with value zero for the maximum over an empty set.

\begin{lemma}\label{lem:probe}
For every $\lambda>0$,
\[
             \min_{x\in I_N}\{F(x)-g-\lambda D(x)\}
                            \le C/\lambda
\]
for an absolute constant $C$.
\end{lemma}

\begin{proof}
Choose $z$ minimizing $F$ and let $G(x)=F(x)-F(z)$,
$r=F(z)-g$. If $r\le0$ take $x=z$. For $r>0$ we will prove that
for some $x$,
\begin{equation}\label{eq:probe}
                  D(x)>c r(r+G(x))
\end{equation}
with an absolute $c>0$. Averaging the expression in the lemma
between this $x$ and $z$, with mass $r/(r+G(x))$ at $x$, then bounds
its minimum by $2r-\lambda cr^2\le1/(\lambda c)$.

Suppose, to the contrary, that
\begin{equation}\label{eq:failure}
              D(x)\le\eta(r+G(x))\quad\text{for all }x,
              \qquad \eta=cr .
\end{equation}
We will choose $c$ sufficiently small. We estimate the contributions
to $r$ of groups of labels. The label $z$ contributes at most
$b(z)\le\sqrt{\eta r}$. Work on each side of $z$ separately,
reflecting the grid so that the side in question lies to the right.
Reflection preserves the grid partitions and exchanges the two
linear weights.

Partition that side, excluding $z$, into maximal dyadic intervals
$A$ whose first distance $d=\min A-z$ is at least their length $h$.
Every singleton on the side qualifies. The parent of a maximal
interval fails the condition, so $h\le d<3h$. The last distance
in the interval is less than $2d$. Consecutive first distances
grow by a factor of at least $4/3$, since the next starts at
$d+h>4d/3$. The same holds for the positive values
$G_A=G(z+d)$ by convexity. Set
\[
                    R_A=\sum_{i\in A}p_i(F(z)-f_i(i)).
\]

\emph{Intervals with $G_A\le r/64$.}
Put $l=\max\{j\ge0:z+j\in I_N,\ G(z+j)\le r/64\}$.
If $l=0$ there are no such intervals. Otherwise let
$v=z+\lceil l/2\rceil$, $u=z+l$. Each of their labels satisfies
$z<i<z+2l$. For $i\ge v$ extrapolate the secant of $f_i$ from
$z$ to $v$, with multiplier $(i-z)/(v-z)\le4$. For $i<v$ extrapolate
backwards from $v,u$, using $(v-i)/(u-v)\le1$. This second case
requires $u>v$. Writing $d_i(x)=|f_i(x)-F(x)|$ gives in both cases
\[
           F(z)-f_i(i)\le r/64+4d_i(v)+3d_i(z)+d_i(u).
\]
By \eqref{eq:failure} the total on the two sides is at most
$r/32+24\sqrt{\eta r}$.

\emph{Intervals with $G_A>r/64$ and $d\ge D_0/128$.}
Here $D_0$ is the least integer radius around $z$ containing at
least half the probability of $J$. The neighborhood $A^+$ contains
this entire central interval since $D_0+d\le129d<387h$.
In particular all three weights of $A$ may be used in \eqref{eq:D}.

Write $P=p(A)$ and $w(i)=\one_A(i)(i-z-d)/h$.
Extrapolating the secant of each $f_i$ from $z$ to $z+d$,
multiplying by $p_i$ and adding gives
\[
 R_A+P G_A
 \le -e_{\one_A}(z+d)+\frac{h}{d}\big(e_w(z)-e_w(z+d)\big).
\]
We discarded $-(h/d)a_wG_A$. Keeping the signs until this point
allows us to estimate each error on the right by $P^{5/8}\sqrt{D(x)}$
at its respective argument. Since $r<64G_A$,
\begin{align}
 R_A&\le -PG_A+27P^{5/8}\sqrt{\eta G_A}\notag\\
    &\le -\tfrac12PG_A+C_1\eta^{4/3}G_A^{-1/3}.
               \label{eq:far}
\end{align}
For the last inequality substitute
$P=y^8(\eta/G_A)^{4/3}$ and bound $27y^5-y^8/2$ from above.
The remainders in \eqref{eq:far} sum to at most $C_2 c^{4/3}r$
by geometric growth of the positive $G_A$.

\emph{The remaining intervals.}
If such intervals occur, $D_0>128$. By minimality of $D_0$ one
side carries probability at least $1/4$ at distances at least $D_0$.
Choose that side as the right side, let $H=\lceil D_0/2\rceil$,
$u=z+H$ and $B=G(u)$. Every interval containing any of those
exterior labels starts at distance at least $H$. If $B>r/64$,
all such intervals occur in \eqref{eq:far}. The sum of the negative
terms retained there is at most $-B/8$. If $B\le r/64$, we can
bound the same sum by zero. A bound valid in both cases is
$-B/8+r/512$.

Each remaining label has distance less than $D_0/64\le H/32$.
For labels on the right use the secant from
$v=z+\lfloor H/32\rfloor$ to $u$, extrapolated backwards by a
factor at most $1/31$. Indeed $i-z<2d\le\lfloor H/32\rfloor$
on each remaining right interval of scale $d$. For labels on the left use the secant from
$z$ to $u$ with factor at most $1/32$. Since $F(v)\ge F(z)$ and
$G(v)\le B$, their total contribution is at most
\[
     B/31+2b(v)+2b(z)+b(u)
          \le B/31+5\sqrt{\eta(r+B)} .
\]
Use $5\sqrt{\eta B}\le B/16+100\eta$ and
$1/31+1/16<1/8$. Adding all the estimates yields
\[
 r\le (1/32+1/512)r+30\sqrt{\eta r}+100\eta+C_2 c^{4/3}r .
\]
The same inequality holds if there are no remaining intervals,
by dropping all negative terms in \eqref{eq:far}. It is impossible
for a sufficiently small absolute $c$, proving \eqref{eq:probe}.
\end{proof}

\section{A finite game with a terminal comparator}\label{sec:prior}

We first prove an upper bound with a finite observation alphabet
$\mathcal Y\subset\R$. At a node the environment specifies a
convex loss $f:I_N\to[0,1]$ and a probability law for the signal
$Y$ at every action $x$, satisfying
\begin{equation}\label{eq:signal}
                  |\E_x Y-f(x)|\le\alpha,\qquad \E_x Y^2\le4.
\end{equation}
For now $\E_x$ refers to the signal law at this node and action.
There is a continuation for every pair $(x,y)$ of action and signal.
An environment tree consists of these data at each nonterminal node
and a label $J\in I_N$ at every leaf. The learner sees its actions
and signals only. A behavioral policy specifies a probability vector
at each such history, from which the next action is drawn with fresh
randomness. The loss paid is always the true $f(x)$.

We will prove that some behavioral policy satisfies, for every tree,
\begin{equation}\label{eq:gridbound}
       \E\sum_{t=1}^T\big(f_t(X_t)-f_t(J)\big)
              \le C\left(T/\lambda+\lambda L+\lambda T\alpha^2\right)
\end{equation}
for any prescribed $\lambda>0$. The label at the reached leaf can
in particular be the least minimizer of the realized sum of losses.
It may depend on every action and signal, including the last one.

\subsection{Two distributions of the label}
Fix a finite prior $\pi$ on environment trees indexed by $g$.
Conditionally on the current public history, continue to write
$\pi$ for the posterior. For a given continuation policy, write
$Q_g$ for the law of the terminal label conditional on tree $g$
and $p=\sum_g\pi_g Q_g$ for its law given the public history alone.
For a probability vector $p$ let
$H(p)=-\sum_i p_i\log p_i$, where $0\log 0=0$, and write
$p_w=\sum_i w(i)p_i$. Define
\begin{align}
 \Phi(\pi,Q)={}& H(p)+\sum_g\pi_g H(Q_g)\notag\\
 &+\sum_{A,w\in\WW_A}
  \min\left\{8p(A^+),\ 
      \sqrt{p_w}+\sqrt{\sum_g\pi_g\sqrt{(Q_g)_w}}\right\}.
                                                        \label{eq:phi}
\end{align}
The sum ranges over all the intervals and weights in
Section~\ref{sec:local}. At each fixed length an index belongs
to at most $801$ enlarged intervals. Bounding each minimum by
its first term gives
\begin{equation}\label{eq:phibd}
             0\le\Phi(\pi,Q)\le 2\log N+8\cdot3\cdot801 L .
\end{equation}

Suppose we have chosen continuation policies following every
$(x,y)$. These choices can be made before choosing the current
action distribution. In fact the posterior $\pi^{xy}$ after forcing
action $x$ and observing $y$ is obtained by weighting $\pi_g$ by
the signal probability at $x$ on tree $g$. It does not depend on
the probability with which the learner selects $x$.

Write $\E_x$ henceforth for the experiment which first draws $g$
from $\pi$ and then draws $y$ from its signal law at the forced
action $x$. Let $Q'_{gxy}$ be the label law under the chosen
continuation on this tree, $p'_{xy}=\E_x[Q'_{gxy}\mid y]$, and
\[
            C_x=\E_x\Phi(\pi^{xy},Q'_{\cdot xy}).
\]
Values at null events may be chosen arbitrarily. For a distribution
$\mu$ of the current action, set
\[
 Q_g=\sum_x\mu_x\E_x[Q'_{gxy}\mid g],\qquad
 \Phi_\mu=\Phi(\pi,Q).
\]
Under this law let $f$ denote the random current loss $f^g$, and
use $J$ with conditional law $Q_g$ in the definitions of
Section~\ref{sec:local}. The next estimates hold even for a forced
action with $\mu_x=0$.

\begin{lemma}\label{lem:jump}
Let $\nu=(\mu+\delta_x)/2$, where $\delta_x$ denotes a point mass.
Set
\[
       G_x=\Phi_\nu-\tfrac12(\Phi_\mu+C_x),\qquad
       \Delta_x=F(x)-\E_x\sum_i f^g(i)Q'_{gxy}(i).
\]
Then $G_x\ge0$, and for an absolute constant $C$,
\begin{equation}\label{eq:jump}
 D(x)\le C(G_x+\alpha^2),\qquad
       |\Delta_x-(F(x)-\E f(J))|\le C\sqrt{G_x}.
\end{equation}
\end{lemma}

\begin{proof}
For fixed $x$ suppress the indices on $Q_g,Q'_{gxy},p'_{xy}$
inside $\E_x$. The public label law at $\nu$ is the average of
$p$ and $\E_x p'$. The hidden law at $g$ is the average of $Q_g$
and $\E_x[Q'\mid g]$. Jensen's inequality gives nonnegative gaps
for both entropy terms and for each root term. For the nested root
first apply concavity conditional on $g$ to the inner root and
then average over $g$ before applying concavity to the outer root.
Each cap is linear in the public law. Taking the minimum preserves
the required inequality term by term. This proves $G_x\ge0$.

For an arbitrary random probability vector $P$ and an independent
copy $\widetilde P$, Pinsker's inequality gives
\[
 H(\E P)-\E H(P)=\E\KL(P\,\|\,\E P)
       \ge \tfrac18\E\norm{P-\widetilde P}_1^2 .
\]
Apply this inequality to the mixture assigning probability $1/2$
to $p$ and $1/2$ to the random $p'$, and similarly conditional on
each $g$ for $Q,Q'$. Keeping the cross terms yields
\begin{equation}\label{eq:entropy}
              \E_x\big(\norm{p'-p}_1^2+\norm{Q'-Q}_1^2\big)
                              \le 16G_x .
\end{equation}
The second inequality in \eqref{eq:jump} follows at once since
$f^g$ takes values in $[0,1]$.

For the signal estimate, let $\widetilde p=\E_x[Q\mid y]$.
This is the projection of the \emph{old} law. Keeping this distinction
allows us to use the second moment in \eqref{eq:signal}. By conditioning
on $g$ and then on $y$ we obtain
\[
 b(x)\le \E_x[\norm{\widetilde p-p}_1|Y|]+2\alpha .
\]
Indeed, the vector with entries $p_i(f_i(x)-F(x))$ equals
$\E_x[(Q-p)f^g(x)]$, and replacing $f^g(x)$ by $Y$ costs at most
$2\alpha$ in $\ell_1$. By conditional Jensen,
$\E_x\norm{\widetilde p-p'}_1^2\le\E_x\norm{Q-Q'}_1^2$.
Thus Cauchy--Schwarz and \eqref{eq:entropy} give
$b(x)^2\le C(G_x+\alpha^2)$.

Fix an interval with $p(A^+)\ge1/2$ and one of its weights $w$.
At $\nu$ the mass of $A^+$ is at least $1/4$, so the cap in
\eqref{eq:phi} is at least two and the sum of roots is at most
two. Thus $G_x$ bounds from above the sum of the two \emph{uncapped}
root gaps for this weight. Write
\[
 u=p_w,\quad u'=p'_w,\quad a=Q_w,\quad a'=Q'_w,\quad
 v=\E_x u',\quad m=(u+v)/2,
\]
and
\[
 U=\E_x(\sqrt{u'}-\sqrt u)^2,\qquad
 V=\E_x(\sqrt{a'}-\sqrt a)^2 .
\]
We can suppose $u>0$.

For a nonnegative random variable $Z$ of positive mean $m_0$,
\[
 \sqrt{m_0}-\E\sqrt Z
     =\frac{\E(\sqrt Z-\sqrt{m_0})^2}{2\sqrt{m_0}}.
\]
For a half mixture of a constant $a_0$ and a random variable $Z_1$
this is at least $\E(\sqrt{a_0}-\sqrt{Z_1})^2/(8\sqrt{m_0})$.
The public root therefore pays at least $U/(8\sqrt m)$.
Applying the same estimate conditionally on $g$ shows that the
inner hidden root has average gap at least $V/8$, since every
conditional mean is at most one. Zero means contribute zero.
The argument of the outer root at $\nu$ is at most $\sqrt m$.
Taking the outer root thus gives at least $V/(16m^{1/4})$
by concavity and the difference-of-squares identity. Hence
\begin{equation}\label{eq:roots}
                    G_x\ge \frac{U}{8\sqrt m}+\frac{V}{16m^{1/4}} .
\end{equation}

If $v>2u$, concavity of the square root gives
$U\ge(\sqrt v-\sqrt u)^2\ge v/16$.
Since $|e_w(x)|\le u$, the desired bound on $e_w(x)^2/u^{5/4}$
follows from $G_x\ge c\sqrt v$. Otherwise, let
$s=\widetilde p_w=\E_x[a\mid y]$. As for the singleton vector,
\[
 |e_w(x)|\le |\E_x[(s-u)Y]|+2\alpha u .
\]
Now $\E_x[(\sqrt s+\sqrt u)^2Y^2]\le16u$, since
$\E_x[sY^2]=\E_x[aY^2]\le4u$ by conditioning on $g$.
Also
\[
 \E_x(\sqrt s-\sqrt u)^2\le 2(U+V).
\]
To check this last inequality, insert $\sqrt{u'}$ and use
$(\sqrt{\E_x[a\mid y]}-\sqrt{\E_x[a'\mid y]})^2
 \le\E_x[(\sqrt a-\sqrt{a'})^2\mid y]$.
Cauchy--Schwarz now gives
\[
                 e_w(x)^2\le64u(U+V)+8\alpha^2u^2 .
\]
Since $m\le3u/2$, \eqref{eq:roots} proves the required estimate
uniformly over the weights. This proves the first inequality of
\eqref{eq:jump}.
\end{proof}

\subsection{Choosing the action}

\begin{proposition}\label{prop:bayes}
For every finite prior on trees of depth $t$ there is a behavioral
policy for which the expected regret against the terminal label
is at most
\[
                Ct(1/\lambda+\lambda\alpha^2)+\lambda\Phi(\pi,Q),
\]
where $Q$ is computed under this very policy.
\end{proposition}

\begin{proof}
Induct on $t$. For $t=0$ use nonnegativity of the potential.
For each $(x,y)$ choose a continuation satisfying the induction
hypothesis at the corresponding posterior. The preceding discussion
shows that these choices can be made independently of $\mu$.
For fixed continuations put
\[
         B(\mu)=\sum_x\mu_x(\Delta_x+\lambda C_x)-\lambda\Phi_\mu .
\]
This is continuous on the probability simplex. Choose a minimizer
$\mu$. The induction step reduces to proving
$B(\mu)\le C(1/\lambda+\lambda\alpha^2)$.

For each $x$, compare $\mu$ with $\nu=(\mu+\delta_x)/2$.
Since $B(\mu)\le B(\nu)$, expansion gives
\[
                 B(\mu)\le\Delta_x-2\lambda G_x .
\]
By Lemma~\ref{lem:jump}, absorbing $C\sqrt{G_x}$ into
$\lambda G_x+C'/\lambda$, we have for every $x$
\[
       B(\mu)\le F(x)-\E f(J)-c\lambda D(x)
                            +C''(1/\lambda+\lambda\alpha^2).
\]
The joint law in this inequality is the one induced by $\mu$.
Taking the minimum over $x$ and applying Lemma~\ref{lem:probe}
proves the induction step.
\end{proof}

\begin{proof}[Proof of \eqref{eq:gridbound}]
By \eqref{eq:phibd} the bound is uniform over finite priors.
A pure plan assigns one action to every possible past history
of actions and signals. There are finitely many such plans, and
independent advance sampling at each history realizes any behavioral
policy as a mixture of them. Against a fixed tree the expected
payoff of a mixture is linear in its probabilities, including the
cost of the label assigned to the realized leaf.

For any finite set of environment trees, finite minimax gives a
mixture of pure plans satisfying \eqref{eq:gridbound} for every
tree in that set. Each tree gives a closed halfspace constraint
on the compact simplex of plan probabilities. The finite intersection
property gives a single mixture for all trees.

Finally, at any history retain the plans which would have made all
the actions recorded there. Normalize their original probabilities
and draw a fresh action from the resulting mixture of prescriptions.
Choose any action if the denominator is zero. For a fixed tree,
the likelihood of the observed signals is the same for all retained
plans, so induction on the history shows that the new rule preserves
the entire path law. This construction works simultaneously for every
tree and gives the asserted behavioral policy.
\end{proof}

\section{Arbitrary observations and adaptive losses}\label{sec:extension}

We now pass to $[0,1]$ and to real observations. Let $N=2^L$ be
the least power of two at least $T+1$ and use the points $i/(N-1)$
indexed by $I_N$. Given the raw observation $Y$, replace it by
\[
          Z=\operatorname{sgn}(Y)\,
             \frac{\lfloor T\min\{|Y|,T\}\rfloor}{T}.
\]
There are finitely many possible symbols. We have $|Z|\le |Y|$
and $T|Y-Z|\le 1+Y^2$.

For each $t$ suppose a pre-action $\sigma$-field contains the past
actions and raw observations and makes the current and previous
grid loss vectors measurable. Given this field the action is drawn
according to the behavioral policy at its history of actions and
quantized symbols. Conditional on this field and the selected action
the noise has mean zero and second moment at most one. Thus the raw
observation has conditional second moment at most two, and the
quantized symbol satisfies \eqref{eq:signal} with $\alpha=3/T$.
In the public-history model we can use $\Hent_{t-1}$ as the
pre-action field. If losses contain additional randomness, it
suffices to adjoin the grid loss vectors through round $t$ and to
require the moment conditions with this enlarged conditioning.
The pre-action fields may in particular contain the entire past.

\subsection{A continuation argument}
We give the transfer from finite trees explicitly, because the
realized comparator depends on future actions. Write $b$ for a
remaining subtree of the behavioral policy. For a vector
$w=(w_i)_{i\in I_N}$ of accumulated regrets against the individual
grid points define
\[
       V(b,w)=\sup_{\mathcal T}\E_{\mathcal T,b}
       \left[w_J+\sum_{\text{remaining }t}
                       (f_t(X_t)-f_t(J))\right].
\]
The supremum is over all finite environment trees of the remaining
depth, including the leaf labels. For each fixed tree the displayed
payoff is affine and $1$-Lipschitz in $w$ in the supremum norm.
Thus $V$ is finite and $1$-Lipschitz in $w$. There are only finitely
many policy nodes. At a terminal node $V(b,w)=\max_i w_i$.

For a given current grid loss $f$ and any admissible signal law
at each action, let $x$ be drawn according to $b$, $y$ the resulting
signal, and $b_{xy}$ the next policy node. We have
\begin{equation}\label{eq:recurse}
 V(b,w)\ \ge\ \E\,
   V\big(b_{xy},\,w+(f(x)-f(i))_{i\in I_N}\big).
\end{equation}
Indeed, fix this root move and append a continuation tree within
$\eta$ of the supremum at each of the finitely many children.
Then let $\eta$ decrease to zero. No selection of trees measurable
in $w$ is needed.

In the actual experiment, condition on the pre-action field and
apply \eqref{eq:recurse} with the conditional probabilities of
each action and symbol. For null actions assign any admissible signal
law. The accumulated vector and node are known at this conditioning.
Iterating the expectation bound shows that the expected regret
against the best grid point in hindsight is at most $V(b_0,0)$
for the initial node $b_0$. By \eqref{eq:gridbound}, taking
$\lambda=\sqrt{T/L}$ gives
\[
                        V(b_0,0)\le C\sqrt{TL}.
\]

For each $x\in[0,1]$, round to a grid point in the direction of
the farther endpoint. The rounded point is a convex combination
of $x$ and that endpoint with weight at most $2/(N-1)$ on the
endpoint. Each loss increases by at most $2/(N-1)$. Taking the
infimum after this pathwise comparison costs at most $2T/(N-1)\le2$.
Since $N\le2T$, this proves the upper bound in part~(2) of
Theorem~\ref{thm:main}.

\begin{remark}\label{rem:noise}
For losses with hidden randomness the conditioning on the past loss
vectors cannot in general be dropped. This is so even if we retain
the current loss in the conditioning. Let $H$ be a hidden fair sign,
let $W_t$ be independent fair signs, and use an independent fair
coin in each round to choose $S_t=H$ or $S_t=W_t$. All these choices
can be made before play, independently of the learner. Put
\[
          f_t(x)=\tfrac12+\tfrac14 S_t(x-\tfrac12),\qquad
          Y_t=\tfrac12+\tfrac12 W_t(X_t-\tfrac12).
\]
The public history is independent of $H$. Conditional on that
history, $X_t$ and $S_t$, the mean of $W_t$ is $S_t/2$. Thus the
noise is centered under this conditioning and bounded by $3/8$.
The learner's expected loss is $T/2$, while
\[
             \E R_T=\tfrac18\E\left|\sum_t S_t\right|\ge T/16
\]
by conditioning on $H$. This example does not arise when the
losses are functions of the public history.
\end{remark}

\section{A fixed objective}\label{sec:stochastic}

We prove part~(1) of Theorem~\ref{thm:main}. The geometric grids
and the contraction of the range follow the splitting algorithm of
Carpentier et al.~\cite[Algorithm 1 and Lemma 3.1]{CRTA}. For cumulative
regret we need to charge both the points queried during a phase and
the possible increase in the infimum after an unsuccessful phase.

\subsection{A phase}
Start with the interval $[0,1]$ and a bound $\Delta=1$ on the
oscillation of $f$ there. Rescale the current interval affinely to
$[0,1]$. If $v=T\Delta^2<1$ or the interval is a singleton, play
its midpoint for the rest of the horizon. Otherwise set
\[
       m=5+\lceil\log_2 v\rceil,\qquad
       \rho=2^{-m},\qquad \gamma=\frac1{4v}.
\]
For each $j=2,\ldots,m$ divide $[2^{-j},2^{1-j}]$ into sixteen
equal intervals. Take their endpoints and the reflections of the
endpoints about $1/2$. The grid has $M=O(1+\log v)$ points. Its
extreme points are $\rho$ and $1-\rho$.

Estimate $f$ at each grid point. Keep the interval spanned by
all grid points with estimates at most $\Delta/4$ above the smallest
estimate. Set $\Delta$ to $\Delta/2$ for the next phase. Stop after
$T$ plays, including if a phase is incomplete.

For the estimate at a point take the median of an odd number
$k=O(\log(2M/\gamma))$ of consecutive block averages, using
$\lceil8192/\Delta^2\rceil$ observations in each block. Given the
past at the start of a block, the centered errors are martingale
differences with conditional second moments at most one. A block
average has probability at most $1/8$ of error exceeding $\Delta/32$
by Chebyshev's inequality. The indicators of bad blocks have
conditional means at most $1/8$. Apply Hoeffding's lemma conditionally to each indicator minus its
conditional mean, a difference with conditional range of length one.
The probability that at least half the blocks are bad is at most
$\exp(-2k(3/8)^2)$. Choose $k$ making this at most $\gamma/M$.
Thus, given the past at entry, all estimates of a completed phase
are within $\Delta/32$ of their means with probability at least
$1-\gamma$. The required length is fixed at entry.

\subsection{Range and accumulated error}
Assume the oscillation at entry is at most $\Delta$, and denote
the infimum on the entering interval by $f_*$. Each grid gap $[a,b]$
satisfies $b-a\le\min(a,1-b)/16$. For $x\in[a,b]$, convexity gives
\[
          f(a)-f(x)\le\frac{x-a}{x}\Delta,\qquad
          f(b)-f(x)\le\frac{b-x}{1-x}\Delta .
\]
Both bounds are at most $\Delta/16$. If $x<\rho$, interpolation
between $x$ and $1$ gives $f(\rho)-f(x)\le\rho\Delta$, and there is
an analogous estimate at the right end.

On a successful phase the best true grid value is at most
$f_*+\Delta/16$. Hence every retained point has value at most
\[
             f_*+\Delta/16+\Delta/4+2\Delta/32<f_*+\Delta/2 .
\]
By convexity this holds on the whole retained interval. Further, if
$f(x)\le f_*+\Delta/16$, then both its grid neighbors, or the single
extreme point in a tail, have value at most $f_*+\Delta/8$ and are
retained. Thus $x$ lies in the retained interval or has a substitute
there with value at most $f(x)+\rho\Delta$. Taking an infimizing
sequence for $x$ proves that the infimum rises by at most $\rho\Delta$.

Over all dyadic ranges with $T\Delta^2\ge1$, the cost of these increases
relative to the original infimum, even if charged for the entire
horizon, is bounded by
\[
                T\sum_\Delta \rho\Delta\le
                      \sum_\Delta(32\Delta)^{-1}=O(\sqrt T).
\]
For each play up to and including the first unsuccessful phase,
the loss above the infimum at entry is at most $\Delta$.
The total charge for these plays is therefore at most
\[
           C\sum_\Delta\frac{(1+\log(T\Delta^2))^2}{\Delta}
                    =O(\sqrt T).
\]
Indeed, for the smallest such $\Delta_0$ one has
$1\le T\Delta_0^2<4$ and the sum for $\Delta=2^j\Delta_0$ is
bounded using $\sum_{j\ge0}(1+j)^2 2^{-j}<\infty$.

Following a first failure every subsequent play stays in the interval
at entry to that phase, where the oscillation bound was still valid.
The extra expected charge is at most
$\sum_\Delta\gamma T\Delta=\sum_\Delta1/(4\Delta)=O(\sqrt T)$.
If there is no failure, exploitation at the end costs at most
$\sqrt T$ above the final infimum. This proves the upper bound.

\subsection{A two-point lower bound}
Put $a=1/(16\sqrt T)$ and take the two functions
$f_\pm(x)=1/2\pm a(x-1/2)$. Return independent Bernoulli draws
conditionally on the current action, with mean $f_\pm(X_t)$.
The noise is bounded by $17/32$, so it satisfies the conditional
exponential moment bound $\E[\exp(\xi_t^2)\mid\Hent_{t-1},X_t]\le2$.
By the chain rule and the Bernoulli chi-square bound the two
transcript laws, including the learner's tape, have relative entropy
at most $12Ta^2$. Their total variation distance is at most $1/4$
by Pinsker's inequality. Averaging over the two signs, the expected
gap on round $t$ is
\[
               \frac a2(1+\E_+X_t-\E_-X_t)\ge\frac{3a}{8}.
\]
Summation gives the lower bound and completes the proof of
Theorem~\ref{thm:main}.

\section{Formal verification}\label{sec:lean}

The ancillary Lean~4 files give separate upper and lower bounds
of the orders in both parts of Theorem~\ref{thm:main}. For the adversarial lower
bound, \texttt{Hard.lower} takes an arbitrary measurable state
machine and an initial law, which may include the full random tape.
It produces a fixed list of bounded quadratic losses against that
law. The file also gives the specialization to policies on raw
observation histories.

For the upper bound, \texttt{Bandit.adaptive\_hindsight} gives a
single behavioral policy for each horizon. It proves the estimate
for every compatible filtered probability law, with the infimum
over the unit interval inside the integral. Compatibility requires
the prescribed conditional action probabilities and, in the noisy
case, the first and second moment conditions of
Section~\ref{sec:extension}. In particular, the statement does
not require an arbitrary opponent to reveal any part of its state.
It bounds the regret under such laws, without constructing a
probability space from arbitrary specified kernels. The formal
proof gives upper constant $49{,}000{,}000$. Its local inequality
uses a different enlargement and distance cutoff from
Lemma~\ref{lem:probe}. It also proves the exact-feedback bound
by direct evaluation on adaptive loss trees.

For the stationary problem \texttt{Fixed.fixed\_upper} and
\texttt{Fixed.fixed\_lower} give the two bounds. The formal proof
uses a factor of eight in the range reduction and recursive medians
in the upper bound, and a random choice of two affine functions
with a fixed mean in the lower bound. Its noise is centered and
bounded by $1/2$ in absolute value. The formal statements give
separate guarantees for causal policies and lower bounds for
learners with a private tape. They do not define a single minimax
value in Lean.

\section*{Use of AI}
This work was prepared with the assistance of a multi-agent system
using models from OpenAI, Anthropic, and Google.

\end{document}